\RequirePackage{fix-cm}
\PassOptionsToPackage{dvipsnames}{xcolor}
\documentclass[10pt,twocolumn,letterpaper]{article}
\usepackage[pagenumbers]{cvpr}
\usepackage[T1]{fontenc}
\usepackage{microtype}
\usepackage{graphicx,booktabs,xspace,xcolor,caption,natbib,amssymb}
\usepackage{multirow,array,tabularx,makecell}
\usepackage{mathtools,bm}
\usepackage{stfloats}
\usepackage{float}
\usepackage{adjustbox}
\usepackage[pagebackref,breaklinks,colorlinks,linkcolor=RoyalBlue,citecolor=RoyalBlue,urlcolor=RoyalBlue]{hyperref}
\usepackage{orcidlink}

\newcommand{\bench}{GeoWeave-Bench\xspace}

\newcommand{\ours}{\textbf{GeoWeave-MF}}
\newcolumntype{Y}{>{\centering\arraybackslash}X}
\newcommand{\tabstyle}{\fontsize{8.5}{10}\selectfont\setlength{\tabcolsep}{3.0pt}\renewcommand{\arraystretch}{1.03}}

\newcommand{\suppref}[1]{Supplement~#1}
\hypersetup{pdftitle={GeoWeave: Aligned Cross-View Benchmark and Method for 3D City Scene Generation},pdfauthor={Xinyu Wang, Muhammad Ibrahim, Atif Mansoor, Ajmal Mian},pdfsubject={arXiv preprint}}

\usepackage{placeins,needspace}

\def\confName{CVPR}
\def\confYear{2027}
\title{GeoWeave: Aligned Cross-View Benchmark and Method for\\
3D City Scene Generation}
\author{Xinyu Wang\,\orcidlink{0009-0008-4065-2472} \quad
Muhammad Ibrahim\,\orcidlink{0000-0002-5376-2477} \quad
Atif Mansoor\,\orcidlink{0000-0001-6940-3914} \quad
Ajmal Mian\textsuperscript{*}\,\orcidlink{0000-0002-5206-3842}\\
The University of Western Australia, Perth, WA 6009, Australia\\
{\small $^{*}$Corresponding author: \tt ajmal.mian@uwa.edu.au}}
\begin{document}
\maketitle
\begin{abstract}
%3D city reconstruction supports autonomous-driving simulation, city planning and virtual reality. However, surveying every street is time-consuming and not always possible, leaving coverage gaps in city surveys and driving datasets. 
Surveying every street for 3D city reconstruction is time-consuming and often impractical, leaving gaps in city surveys and driving datasets. 
We introduce GeoWeave, an aligned benchmark and method for completing these gaps from sparse street-level RGB images and LiDAR point clouds, together with overhead RGB, available elevation data and map semantics. GeoWeave-Bench provides more than 420,000 frame entries in 3,734 candidate gap windows from four driving datasets, linking ground observations to overhead layers in a common geographic coordinate system. To account for residual misregistration, GeoWeave-MF retains alternative alignments and models the registration error shared by observations from each source. Within each alignment hypothesis, Schur-complement marginalisation discounts structural constraints that can be explained by source registration errors. The remaining structural information defines the coordinates used for both flow training and sampling. We use joint Gaussian and layered-road decoding to produce one persistent 3D scene across overlapping tiles. We evaluate rendering fidelity against real reference frames and spatial placement through retrieval-based localisation. 
Experiments on TruckDrive, ZOD, and Waymo datasets show that GeoWeave-MF achieves the best PSNR and the lowest localization error. 
In zero-shot setting on nuScenes dataset, it achieves a midpoint retrieval error reduction of 22.4\% compared to VACE-14B. We will release the benchmark, including registration transforms, gap definitions, splits and evaluation code.
%of 22.2~m, compared with 28.6~m for VACE-14B. 
%Under a common 10~m overhead translation, its macro-averaged midpoint error is 15.80~m, compared with 22.00~m for the matched variant without Schur correction, a 28.2\% reduction.
\end{abstract}

\begin{figure*}[t]
\centering
\includegraphics[width=\textwidth]{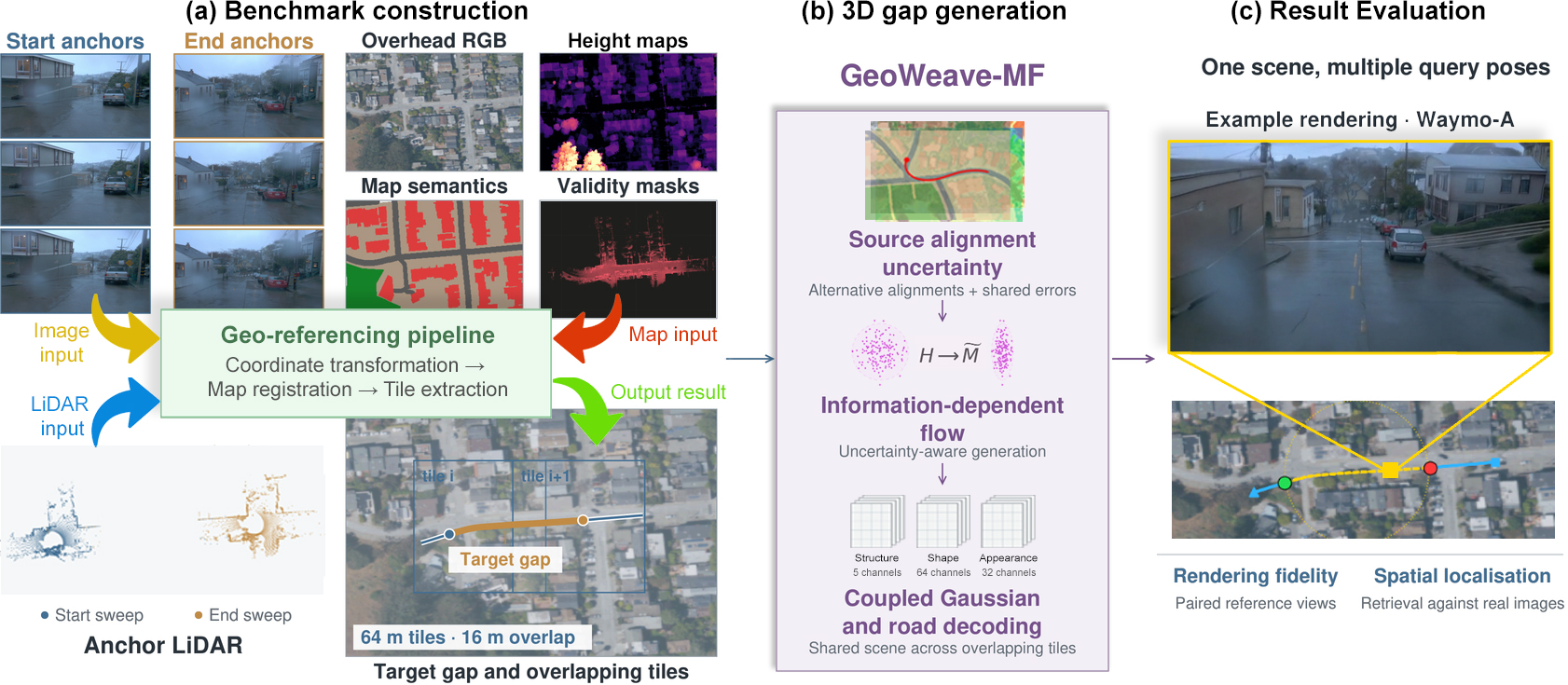}
\vspace{-5mm}
\caption{\textbf{GeoWeave overview.} (a) GeoWeave-Bench combines ground inputs (RGB images, LiDAR scans and recorded trajectories) with overhead imagery, road maps, semantic layers and available elevation data. Our georeferencing pipeline links the ground observations and overhead layers by expressing them in a common geographic coordinate system. (b) GeoWeave-MF uses registration-marginalised source information to define flow coordinates. Coupled Gaussian and layered-road decoding produces one persistent 3D scene across overlapping tiles. (c) The scene is rendered at query poses along the road and evaluated using reference-view rendering fidelity and retrieval-based localisation.}
\label{fig:pipeline}
\end{figure*}

\vspace{-3mm}
\section{Introduction}
\vspace{-1mm}
Reconstructing 3D cities is useful for autonomous-driving simulation, city planning and virtual reality~\cite{horizongs,sat2city}.
Complete street-level coverage requires repeated, time-consuming surveys~\cite{crossviewsplatter}. Moreover, restricted access and occlusions can still leave some areas unobserved. 
%These limitations also appear in driving datasets as incomplete coverage and gaps between recordings. 
Therefore, gaps appear in surveys and driving datasets due to incomplete coverage.  
Overhead imagery, elevation data and map semantics provide spatial context beyond the recorded routes~\cite{crossviewsplatter,sat2city}. 
%Studying this task requires \emph{geographically linked} ground and overhead data, together with an evaluation protocol that measures rendering fidelity and spatial placement.
To exploit these complementary overhead data for 3D generation of missing areas, we must geographically link them with the ground recordings. And to evaluate the generation results, we must define a protocol that measures the rendering fidelity and the accuracy of spatial placement.

Gaussian splatting-based reconstruction and feed-forward models infer 3D scenes from observed views~\cite{kerbl2023gaussians,depthsplat,evolsplat}.
Cross-view fusion can add georeferenced overhead observations~\cite{crossviewsplatter} to the ground-based views. Generative methods extend reconstruction to unobserved views~\cite{scendi,gen3r,recondreamerpp}. However, even after georeferencing, residual alignment errors complicate the use of these sources. An offset in one overhead source affects all observations derived from it, while repeated buildings and road layouts can lead to several plausible alignments. The resulting geometric errors remain correlated as the number of pixels or tokens increases. Scene generation therefore needs to account for both alignment ambiguity and the shared uncertainty within each alignment. To address these problems, there is a need for a benchmark that provides data along with an evaluation protocol.

We fill the gap and introduce GeoWeave, an aligned cross-view benchmark and method for completing 3D city scenes across coverage gaps. GeoWeave-Bench links existing camera and LiDAR records to external overhead RGB, available elevation data and map semantics through dataset-specific map registration. % checks. 
Each input contains three anchor frames at each gap boundary, their LiDAR returns, the corresponding overhead data and a road centreline. TruckDrive, ZOD and Waymo provide real reference images inside each evaluation gap. We reserve nuScenes for zero-shot evaluation on gaps without reference images captured within the gaps on the query date. We evaluate visual quality and spatial placement through rendering fidelity and retrieval-based localisation. Our method, GeoWeave-MF (Marginalised Flow), uses source registration uncertainty to guide 3D generation. It retains alternative alignments and marginalises the shared source transform within each one, discounting constraints explainable by registration errors. The resulting structural information defines the residual coordinates used throughout flow training and sampling. A shared decoder couples 3D Gaussians with layered road surfaces, while overlap consistency maintains a persistent scene across tiles. 

We evaluate rendering fidelity over the full gap and its central third, and report midpoint localisation separately from the boundary-inclusive three-position score. On TruckDrive, ZOD and Waymo, GeoWeave-MF achieves the highest full-gap PSNR values of 21.79, 17.17 and 19.33~dB, respectively. Its corresponding midpoint retrieval errors of 5.1, 10.6 and 7.6~m are also the lowest among the compared methods. Over the central third of the gaps, it achieves the highest PSNR and SSIM and the lowest LPIPS on all three datasets. On zero-shot nuScenes, midpoint error is 22.2~m for GeoWeave-MF and 28.6~m for VACE-14B, a 22.4\% reduction. Matched-backbone ablations show small native-registration gains and larger advantages under common overhead translations. From native registration to a 10~m translation, mean midpoint retrieval error across the four datasets increases by 4.42~m for the full model and by 7.62~m for the variant without Schur correction.
Our contributions are:
\begin{itemize}
\item \textbf{An aligned cross-view benchmark for 3D city scene generation.}
GeoWeave-Bench links four existing driving datasets to overhead RGB, %available 
DSM data and map semantics, with geographic splits and a common six-frame protocol for reference-view and zero-shot evaluation. The registration outputs, and splits will be made publicly available.

\item \textbf{A registration-aware generative flow.}
We propose GeoWeave-MF, which retains alternative source alignments and marginalises shared registration errors to construct information-dependent flow coordinates. These coordinates adapt structural noise and velocity-loss weighting, with the same transform used during training and sampling.

\item \textbf{A coupled Gaussian and road decoder.}
We develop a joint decoder that projects road Gaussians onto predicted layered spline surfaces, linking rendered appearance to road geometry. Shared noise and overlap losses constrain neighboring tiles, which are stitched into one persistent scene for all query views.
\end{itemize}

\section{Related Work}
\textbf{City reconstruction and generative scene completion.}
Gaussian splatting supports both per-scene optimisation~\cite{kerbl2023gaussians} and feed-forward reconstruction from sparse views~\cite{pixelsplat,mvsplat,depthsplat,evolsplat}. Other methods extend Gaussian reconstruction to city scale~\cite{vastgaussian,citygaussian} and dynamic driving scenes~\cite{streetgaussians}. Geometric foundation models recover scene structure from images~\cite{dust3r,mast3r,vggt}. ReconDreamer and ReconDreamer++ use generative view restoration to extend driving-scene reconstruction beyond observed views~\cite{recondreamer,recondreamerpp}. ScenDi and Gen3R combine generative modelling with 3D scene representations~\cite{scendi,gen3r}. InfiniCube supports map-conditioned generation of dynamic driving scenes~\cite{infinicube}.

\noindent \textbf{Cross-view city scene modelling.}
Satellite and aerial imagery complement street views with broader geographic coverage. Sat2Density, Sat2Scene and Sat2City infer ground-level appearance or 3D structure from satellite imagery~\cite{sat2density,sat2scene,sat2city}. Horizon-GS reconstructs a shared Gaussian scene from aerial and street images~\cite{horizongs}. Cross-View Splatter predicts Gaussians from georeferenced ground and satellite imagery~\cite{crossviewsplatter}. GeoWeave-Bench pairs driving observations with overhead RGB, available elevation data and map semantics for gap completion. GeoWeave-MF accounts for alternative alignments and registration errors shared by observations from each overhead source.

\noindent \textbf{Registration uncertainty and measurement-conditioned generation.}
Diffusion posterior sampling and null-space methods condition generation on observations through known measurement operators~\cite{dps,ddnm}. BlindDPS jointly estimates the image and the unknown operator~\cite{blinddps}. Camera pose refinement accounts for uncertainty in pose priors and Gaussian scene geometry~\cite{poserefine}. Schur elimination is a standard tool for marginalising nuisance variables in geometric estimation~\cite{triggsba}. We use this operation to marginalise the shared transform of an overhead source and account for correlated registration errors within each alignment hypothesis.

\noindent \textbf{Geometry-dependent flow matching.}
Flow matching and rectified flow learn generative transport through velocity regression~\cite{flowmatching,rectifiedflow}. Carr\'e du champ flow matching adapts noise covariance to the local geometry of the data distribution~\cite{cdcfm}. GeoWeave instead derives its flow coordinates from observation constraints after marginalising source registration errors. The resulting transform shapes the structural noise and velocity-regression loss and is used consistently during sampling.

\noindent \textbf{Rendering fidelity and spatial localisation.}
EUVS evaluates city view extrapolation using multiple traversals~\cite{euvs}. Reference-view metrics quantify rendering fidelity~\cite{lpips,ssim}, but do not directly measure geographic placement. We use MegaLoc~\cite{megaloc} to retrieve a georeferenced real image for each generated query and report their along-route separation. This supports evaluation on gaps without paired reference images from the query date.

\section{GeoWeave-Bench}
\label{sec:benchmark}
\bench evaluates 3D city scene completion from boundary observations and georeferenced overhead data. Table~\ref{tab:benchmark_summary} summarises the source inventory and candidate windows. Source products, alignment diagnostics and detailed evaluation procedures are provided in \suppref{S2}--\suppref{S4}.

\begin{table*}[t]
\centering\tabstyle
\caption{\textbf{Benchmark composition by gap length.} Each cell reports candidate windows / frame entries. Totals sum across gap-length settings; frame entries may include repeated source records. These are construction counts, not final evaluation counts.}
\label{tab:benchmark_summary}
\begin{tabular*}{\textwidth}{@{\extracolsep{\fill}}lrrrrr@{}}
\toprule
\textbf{Dataset}
& \textbf{30~m}
& \textbf{60~m}
& \textbf{150~m}
& \textbf{300~m}
& \textbf{Total across lengths}\\
\midrule
Waymo Perception~\cite{waymo}
& 15 / 1,525
& 11 / 1,301
& 2 / 308
& 0 / 0
& \textbf{28 / 3,134}\\
nuScenes~\cite{nuscenes}
& 682 / 94,253
& 482 / 79,134
& 30 / 5,924
& 0 / 0
& \textbf{1,194 / 179,311}\\
TruckDrive~\cite{truckdrive}
& 265 / 5,614
& 207 / 5,503
& 92 / 4,884
& 54 / 4,922
& \textbf{618 / 20,923}\\
ZOD~\cite{zod}
& 788 / 56,346
& 629 / 56,114
& 307 / 54,086
& 170 / 52,566
& \textbf{1,894 / 219,112}\\
\midrule
\textbf{Total}
& \textbf{1,750 / 157,738}
& \textbf{1,329 / 142,052}
& \textbf{431 / 65,202}
& \textbf{224 / 57,488}
& \textbf{3,734 / 422,480}\\
\bottomrule
\end{tabular*}
\end{table*}

\subsection{Data and inputs}
\label{sec:sources}
The evaluated RGB-O-L setting uses three front-camera frames at each gap boundary, their LiDAR returns, overhead RGB, available elevation, map semantics, validity masks and a planar road centreline. Each 64~m scene tile retrieves a centred $150\times150$~m overhead pack at $512\times512$ pixels, retaining source identities, native resolutions and elevation datums. This fixes the overhead context per tile across gap lengths. Georeferencing uses complete native trajectories offline. Subsequent generation and source calibration exclude interior images and scans.

Gap length is measured along the route between the innermost anchors, whose fields of view can overlap the nearby gap interior. Reference and generated camera positions are projected onto the nearest point of the gap trajectory. The central third contains positions between one-third and two-thirds of the route length, rather than the middle third of frame indices. This definition accommodates differences in vehicle speed without assuming that the central region is invisible from every anchor.

All windows from one native unit remain in the same geographic component, with repeated traversals and overlapping observation supports merged. Camera support is truncated at 80~m, and an initial 250~m buffer expands until partition supports are disjoint. Components in TruckDrive, ZOD and Waymo are ordered by SHA-256 hash with seed 2027 and split 70/20/10 into training, validation and test. This geographic split is separate from the within-input measurement partition. Training excludes nuScenes.

\subsection{Completion settings}
Reference-view completion uses held-out gaps in TruckDrive, ZOD and Waymo, with recorded interior images reserved for evaluation. Zero-shot completion uses 15 gaps between consecutive nuScenes recordings, without paired interior images from the query date. The retrieval galleries contain boundary observations and recordings of the same roads from other dates. These 15 gaps are separate from the within-recording nuScenes candidates in Table~\ref{tab:benchmark_summary}.

\subsection{Evaluation protocol}
\label{sec:metrics}
\label{sec:protocol}
GeoWeave-Bench evaluates rendering fidelity using PSNR, SSIM~\cite{ssim} and LPIPS~\cite{lpips} at held-out front-camera poses. We report these metrics over the full gap and its central third, using reference images at $1280\times704$ with the prescribed heading correction and ego-vehicle mask. For spatial localisation, MegaLoc~\cite{megaloc} retrieves a georeferenced real image for each rendered query. We measure the along-route distance between the query and retrieved positions, reporting the midpoint error and the median error across the start, midpoint and end. Dataset scores average the per-gap results. Each method generates one scene per gap. Further evaluation details are provided in \suppref{S4}.

\begin{figure*}[t]
\centering
\includegraphics[width=\textwidth]{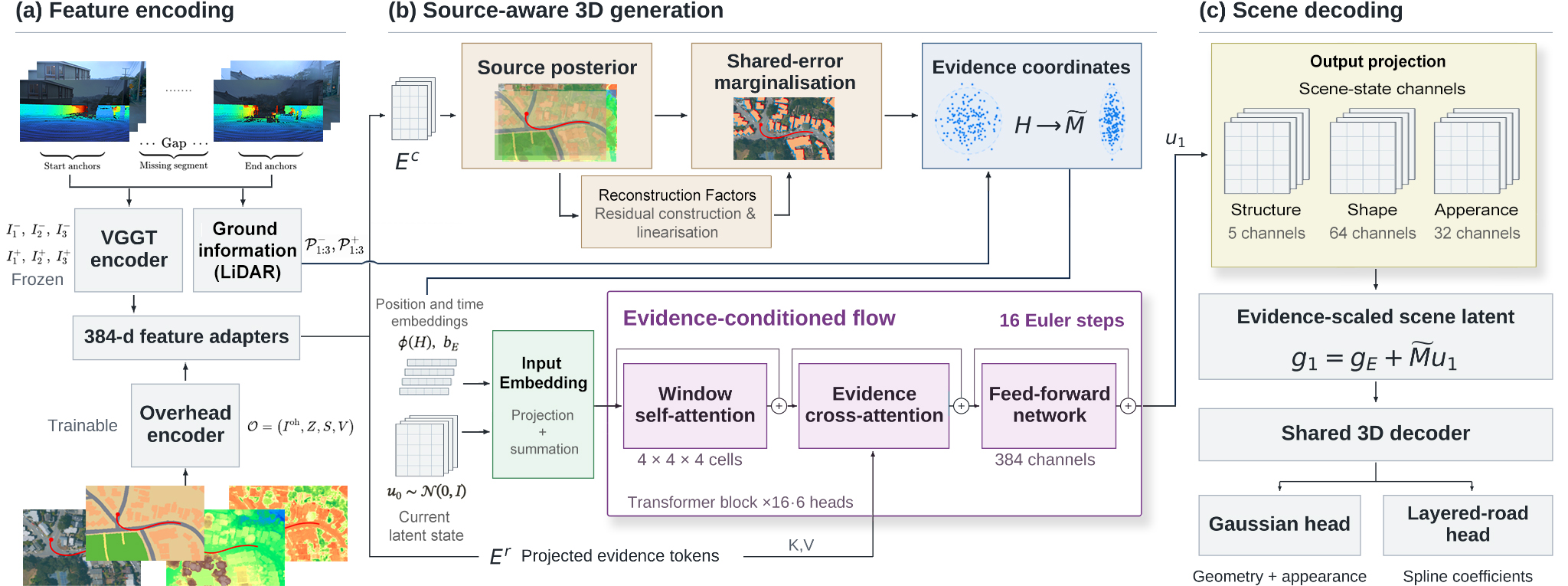}
\caption{\textbf{From source uncertainty to generative coordinates.} Measurement partitions separate calibration and reconstruction inputs. Schur-complement marginalisation accounts for the transform shared by each source and defines information coordinates for flow training and sampling. The sampled source hypotheses and information operator remain fixed over 16 sampling steps, followed by joint Gaussian and layered-road decoding.}
\label{fig:method}
\end{figure*}

\Needspace{6\baselineskip}

\section{Methodology}
\label{sec:method}
We first estimates source alignments, then marginalises their shared transforms to construct the flow coordinates, and finally generates and decodes the scene (Figure~\ref{fig:method}). We generate $64\times64\times32$~m tiles with 16~m horizontal overlap. Each tile contains $32\times32\times16=16{,}384$ cells at 2~m spacing, each storing three displacement coordinates, an occupancy logit and a road height. Permitted ground observations define the base $g_E$, with unobserved cells distinguished from observed empty space.

\subsection{Source-level registration uncertainty}
\label{sec:nuisance}
A source denotes an acquisition whose derivatives share one registration transform. We preserve the parent source identity for crops and derived channels, without treating them as new sources. Conversely, overhead RGB, a height survey and a road map may share a raster grid while retaining separate source identities. Source identity determines which observations share a transform, while native measurement identity determines which entries are duplicates.
For $y_i=x+\delta+\epsilon_i$, with shared $\delta\sim\mathcal N(0,\sigma_\delta^2)$ and independent $\epsilon_i\sim\mathcal N(0,\sigma^2)$, averaging $n$ measurements leaves variance $\sigma_\delta^2+\sigma^2/n$. We therefore assign one registration variable per source. We use a calibration head to model $\delta_s=(\Delta e,\Delta n,\Delta\psi,\Delta z)$ with four Gaussian components and a no-match atom:
\begin{equation}
\begin{aligned}
q_s(\delta_s\mid E_s^c)&=\pi_{s0}\Delta_{\emptyset}
+\sum_{k=1}^{4}\pi_{sk}\mathcal N(\delta_s\mid\mu_{sk},\Sigma_{sk}),\\
\Sigma_{sk}&=L_{sk}L_{sk}^{\top}+\operatorname{diag}(\sigma_0^2).
\end{aligned}
\label{eq:posterior}
\end{equation}
Here $E_s^c$ is calibration evidence, $\Delta_{\emptyset}$ denotes no-match, and the five weights sum to one. Components retain alternative alignments from repeated structures, with covariances describing within-mode uncertainty. We set the standard-deviation floors to 0.05~m for translation and height and $0.1^\circ$ for yaw.

Before encoding, we split native measurement groups 70/20/10 into reconstruction, calibration and audit sets. Derivatives inherit their parent assignment, keeping calibration and reconstruction constraints disjoint. We supervise calibration using injected transforms and same-category replacements from incorrect locations. We suppress sources with $\pi_{s0}>0.8$. Otherwise, we sample one of the five components per source and scene. All tiles share the draw and express its parameters in a common coordinate frame. No-match removes the source's reconstruction factors and conditioning tokens. We keep the mean and covariance of a valid component fixed during flow sampling.

\subsection{Marginalised structural information}
\label{sec:schur}
During training and inference, we linearise depth, free-space and cross-view residuals at $(g_E,\mu_{sk})$, using scales of 1~m for metric coordinates, 1 for logits and $1^\circ$ for source yaw. With scene and registration Jacobians $J_{g,s}$ and $J_{\delta,s}$, define $A_s=J_{g,s}^{\top}W_sJ_{g,s}$, $B_s=J_{g,s}^{\top}W_sJ_{\delta,s}$ and $C_s=J_{\delta,s}^{\top}W_sJ_{\delta,s}+\Sigma_{sk}^{-1}$. We marginalise the shared source transforms using the Schur complement to obtain
\begin{equation}
\begin{aligned}
H&=H_{\mathrm{ground}}+\sum_s\left(A_s-B_sC_s^{-1}B_s^{\top}\right),\\
W_{s,i}&=c_{s,i}^{-1}\Omega_{s,i}^{-1},
\end{aligned}
\label{eq:information}
\end{equation}
where $\Omega_{s,i}$ is measurement covariance and $c_{s,i}$ counts copies of one native measurement. For identical copies, the factor $c_{s,i}^{-1}$ preserves the original measurement's total residual contribution. Define $H_s=A_s-B_sC_s^{-1}B_s^{\top}$. Positive measurement covariances and source priors give $0\preceq H_s\preceq A_s$. For a structural direction $v$, the removed information is $\|C_s^{-1/2}B_s^{\top}v\|_2^2$. It vanishes when $B_s^{\top}v=0$, so directions uncoupled from source registration retain their information. Marginalisation therefore acts on combinations of scene variables affected by a shared transform, rather than uniformly downweighting all constraints from a source.

To apply $H$ to $v$, we compute $A_sv$ through successive Jacobian products, solve $C_sa_s=B_s^{\top}v$, and accumulate $A_sv-B_sa_s$ with $H_{\mathrm{ground}}v$. Each nuisance system is $4\times4$, even when the source spans many cells. This retains cross-cell coupling without storing a dense scene information matrix.

$H_{\mathrm{ground}}$ combines image cross-view constraints with reconstruction-group anchor-LiDAR depth and free-space constraints in RGB-O-L. RGB-O omits these LiDAR residuals. We use VGGT geometry only for initialisation and conditioning. Footprint-derived heights and GLO-30 only condition generation, whereas valid measured heights with documented datums contribute residuals to $H$. We obtain source covariances from the calibration groups and compute Jacobians from the reconstruction groups. Permitted observations alone determine the linearisation point, support and visibility. We hold $H$ fixed per trajectory and detach it from generation losses. We update the calibration head using only calibration supervision.

\begin{figure*}[t]
\centering
\includegraphics[width=\textwidth]{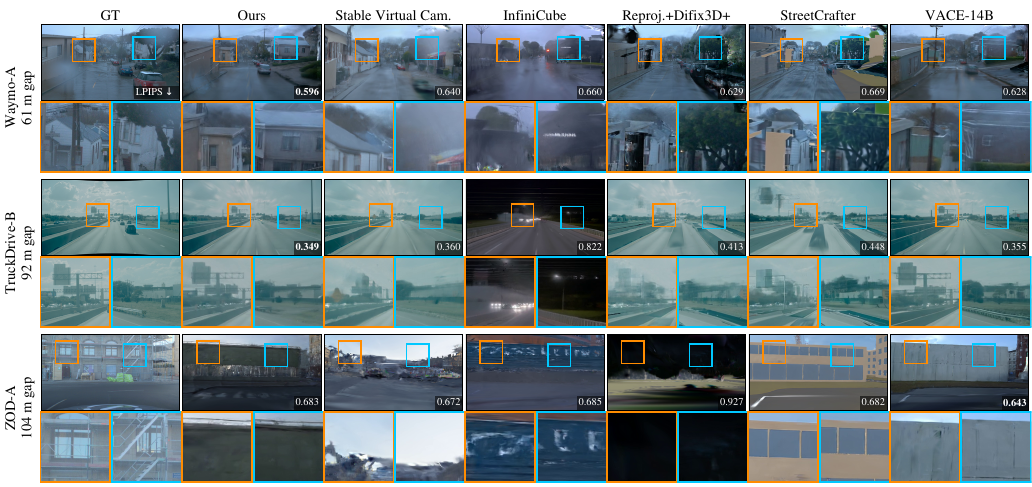}
\caption{\textbf{Gap completion at held-out camera poses.} GT denotes the reference image at the query pose. All method outputs are rendered as 3DGS scenes at the same pose. Orange and cyan boxes mark crops enlarged below each view. Values are per-image LPIPS, with the best displayed method in bold. ZOD scores use rows 0 to 623, excluding the bottom 80 rows.}
\label{fig:qualitative}
\end{figure*}

\begin{table*}[t]
\centering\tabstyle
\setlength{\tabcolsep}{2.3pt}
\caption{\textbf{Rendering fidelity on reference-view gaps.} Generated images are compared with real references at $1280\times704$, with the ego vehicle masked. (a) Full gap. (b) Central third. Each method uses one scene sample and common rendering poses, but conditioning differs as shown in the Input column. Bold indicates the best reported value per column, excluding Baseline.}
\label{tab:main}
\textbf{(a) Full gap}\par\smallskip
\begin{tabular*}{\textwidth}{@{\extracolsep{\fill}}llrrrrrrrrr@{}}
\toprule
& &\multicolumn{3}{c}{TruckDrive}&\multicolumn{3}{c}{ZOD}&\multicolumn{3}{c}{Waymo}\\
\cmidrule(lr){3-5}\cmidrule(lr){6-8}\cmidrule(l){9-11}
Method&Input&LPIPS\,$\downarrow$&PSNR\,$\uparrow$&SSIM\,$\uparrow$&LPIPS\,$\downarrow$&PSNR\,$\uparrow$&SSIM\,$\uparrow$&LPIPS\,$\downarrow$&PSNR\,$\uparrow$&SSIM\,$\uparrow$\\
\midrule
Baseline & \texttt{B} & 0.454 & 16.12 & 0.601 & 0.681 & 9.84 & 0.319 & 0.586 & 14.70 & 0.400\\
Anchor reprojection & \texttt{B,D} & 0.369 & 19.39 & 0.759 & 0.626 & 15.47 & 0.626 & \textbf{0.528} & 17.60 & 0.639\\
\midrule
Vista~\cite{vista} & \texttt{3S,W} & 0.379 & 20.26 & 0.791 & 0.686 & 13.93 & 0.582 & 0.589 & 13.81 & 0.683\\
InfiniCube~\cite{infinicube} & \texttt{V,P,T} & 0.612 & 9.63 & 0.515 & 0.659 & 14.24 & 0.642 & 0.612 & 17.35 & 0.700\\
Reprojection + Difix3D+~\cite{difix3d} & \texttt{B,D} & 0.371 & 19.83 & 0.751 & 0.602 & 15.70 & 0.611 & 0.534 & 16.49 & 0.596\\
VACE-1.3B~\cite{vace} & \texttt{B,D,T} & 0.359 & 20.35 & 0.756 & 0.586 & 16.31 & 0.632 & 0.568 & 16.27 & 0.589\\
VACE-14B~\cite{vace} & \texttt{B,D,T} & 0.363 & 19.92 & 0.753 & 0.585 & 15.51 & 0.648 & 0.547 & 18.31 & 0.672\\
VACE-14B, no geometry & \texttt{B,T} & 0.357 & 20.45 & 0.769 & \textbf{0.581} & 16.32 & 0.651 & 0.561 & 16.30 & 0.684\\
Stable Virtual Camera~\cite{svc} & \texttt{6B,P} & 0.357 & 21.35 & 0.791 & 0.591 & 16.77 & \textbf{0.658} & 0.557 & 17.54 & 0.683\\
Sat3DGen~\cite{sat3dgen} & \texttt{R,P} & 0.545 & 11.10 & 0.704 & 0.745 & 8.63 & 0.515 & 0.700 & 8.79 & 0.545\\
\midrule
\ours & \texttt{6B,L,O} & \textbf{0.351} & \textbf{21.79} & \textbf{0.802} & 0.586 & \textbf{17.17} & 0.656 & 0.611 & \textbf{19.33} & \textbf{0.701}\\
\bottomrule
\end{tabular*}\par\medskip
\textbf{(b) Central third}\par\smallskip
\begin{tabular*}{\textwidth}{@{\extracolsep{\fill}}llrrrrrrrrr@{}}
\toprule
& &\multicolumn{3}{c}{TruckDrive}&\multicolumn{3}{c}{ZOD}&\multicolumn{3}{c}{Waymo}\\
\cmidrule(lr){3-5}\cmidrule(lr){6-8}\cmidrule(l){9-11}
Method&Input&LPIPS\,$\downarrow$&PSNR\,$\uparrow$&SSIM\,$\uparrow$&LPIPS\,$\downarrow$&PSNR\,$\uparrow$&SSIM\,$\uparrow$&LPIPS\,$\downarrow$&PSNR\,$\uparrow$&SSIM\,$\uparrow$\\
\midrule
Baseline & \texttt{B} & 0.479 & 15.77 & 0.560 & 0.702 & 9.37 & 0.257 & 0.631 & 12.44 & 0.272\\
Anchor reprojection & \texttt{B,D} & 0.375 & 18.63 & 0.750 & 0.636 & 14.25 & 0.596 & 0.558 & 16.47 & 0.606\\
\midrule
Vista~\cite{vista} & \texttt{3S,W} & 0.380 & 20.13 & 0.789 & 0.635 & 14.65 & 0.638 & 0.603 & 13.38 & 0.654\\
InfiniCube~\cite{infinicube} & \texttt{V,P,T} & 0.622 & 9.78 & 0.554 & 0.659 & 14.31 & 0.639 & 0.634 & 16.54 & 0.682\\
Reprojection + Difix3D+~\cite{difix3d} & \texttt{B,D} & 0.377 & 19.30 & 0.741 & 0.605 & 14.76 & 0.578 & 0.557 & 14.93 & 0.548\\
VACE-1.3B~\cite{vace} & \texttt{B,D,T} & 0.361 & 20.31 & 0.754 & 0.570 & 16.73 & 0.643 & 0.581 & 15.33 & 0.556\\
VACE-14B~\cite{vace} & \texttt{B,D,T} & 0.364 & 19.58 & 0.744 & 0.570 & 16.20 & 0.657 & 0.563 & 17.88 & 0.660\\
VACE-14B, no geometry & \texttt{B,T} & 0.361 & 19.89 & 0.761 & 0.583 & 17.06 & 0.650 & 0.576 & 15.75 & 0.668\\
Stable Virtual Camera~\cite{svc} & \texttt{6B,P} & 0.363 & 21.02 & 0.789 & 0.586 & 16.72 & 0.660 & 0.578 & 16.47 & 0.666\\
Sat3DGen~\cite{sat3dgen} & \texttt{R,P} & 0.561 & 10.61 & 0.693 & 0.752 & 8.00 & 0.496 & 0.715 & 8.08 & 0.517\\
\midrule
\ours & \texttt{6B,L,O} & \textbf{0.351} & \textbf{21.69} & \textbf{0.792} & \textbf{0.562} & \textbf{17.25} & \textbf{0.662} & \textbf{0.553} & \textbf{18.07} & \textbf{0.700}\\
\bottomrule
\end{tabular*}
\par\smallskip
\begin{minipage}{\textwidth}
\footnotesize
Baseline uses real boundary anchors only. B: boundary RGB anchors. 6B: three per boundary. 3S: three starting frames. L: anchor LiDAR. O: overhead RGB, elevation, semantics, validity masks and a planar centreline. D/V: overhead-derived depth/voxels. R: satellite RGB. T: text. P: query poses used for generation. W: trajectory waypoints. All methods use the prescribed poses for final rendering.
\end{minipage}
\end{table*}

\begin{figure*}[t]
\centering
\includegraphics[width=\textwidth]{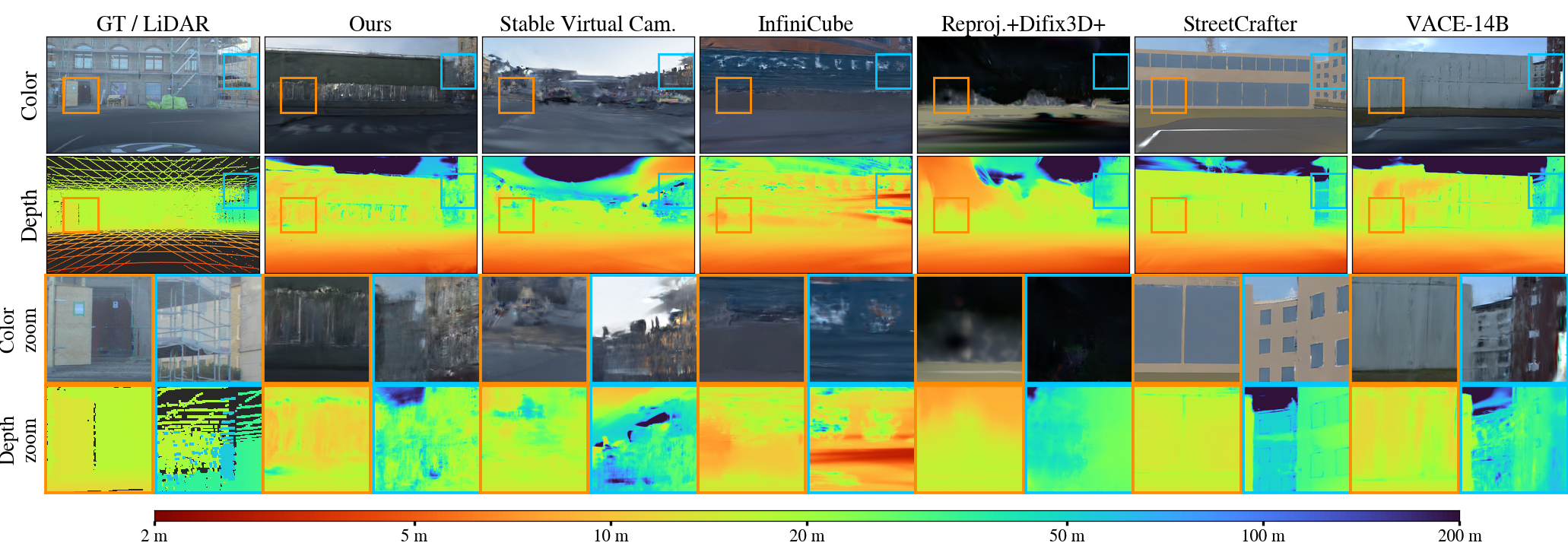}
\caption{\textbf{Colour and depth comparison on ZOD-A.} The first column shows the real image and projected LiDAR at the query pose; the LiDAR is displayed with $5\times5$ dilation. Depth uses a shared logarithmic scale from 2 to 200~m. Gaussian pixels with opacity at most 0.5 are black. Matched crops expose facade errors.}
\label{fig:geometry}
\end{figure*}

\subsection{Flow matching in information-dependent coordinates}
\label{sec:coords}
We define the residual coordinates for training and sampling as
\begin{equation}
\begin{aligned}
M&=0.05I+0.95(H+I)^{-1},\\
\widetilde M&=\operatorname{diag}(M,I_{\mathrm{shape}},I_{\mathrm{app}}).
\end{aligned}
\label{eq:operator}
\end{equation}
Along an eigenvector of $H$ with eigenvalue $\lambda$, the scale is $m(\lambda)=(1+0.05\lambda)/(1+\lambda)$. Unconstrained directions keep unit scale, while increasing information contracts the scale towards 0.05. For $H\succeq0$, $M$ is invertible and its condition number is at most 20. To apply $M^{-1}$ to a vector $b$, we solve $(0.05H+I)x=b$ and return $(H+I)x$. This uses the matrix-free action of $H$ without explicitly inverting the scene matrix. The frozen reference encoder supplies 64 shape and 32 appearance channels per cell, which retain identity coordinates under $\widetilde M$.

For target $g^*$, set $\eta^*=\widetilde M^{-1}(g^*-g_E)$. With $t\sim\mathcal U(0,1)$ and $\epsilon\sim\mathcal N(0,I)$,
\begin{equation}
\begin{aligned}
u_t&=(1-t)\epsilon+t\eta^*,\qquad g_1=g_E+\widetilde M u_1,\\
\mathcal L_{\mathrm{FM}}&=\mathbb E\left[\left\|v_\theta(u_t,t,E,H)-(\eta^*-\epsilon)\right\|_2^2\right].
\end{aligned}
\label{eq:flow}
\end{equation}
With $M$ fixed for a sampled alignment, the structural residual is $z=Mu$, where $u$ denotes the structural block of the flow state. Isotropic initial noise in this block has covariance $M^2$ after mapping to $z$. Velocity errors in the two coordinates satisfy $\|\Delta v_u\|_2^2=\Delta v_z^{\top}M^{-2}\Delta v_z$. Stronger information therefore contracts initial noise and increases the corresponding velocity-error penalty, with directional weights $((1+\lambda)/(1+0.05\lambda))^2\leq400$. The resulting metric can couple errors across cells rather than weighting each cell independently. An invertible coordinate change does not increase the expressiveness of an unrestricted generator. Here it changes the noise distribution, loss weighting and conditioning coordinates used by the finite-capacity network. The transform is not a posterior covariance factor and imposes no hard displacement bound.

The network receives $\phi_i(H)=\log(1+\operatorname{diag}H_{ii})$ and $b_E=\widetilde M^{-1}g_E$, where $H_{ii}$ is the cell's $5\times5$ structural block. We project these features and $u_t$ separately to a common hidden dimension, then sum them with positional and time embeddings. We use the full operator for coordinate transformations and introduce reconstruction evidence $E$ through cross-attention. The $M=I$ control retains the evidence, information summaries and architecture, with coordinate-dependent inputs recomputed so that $b_E=g_E$.

We encode ground images using a frozen VGGT~\cite{vggt} backbone at $518\times294$. We process overhead packs using a four-block, width-384 encoder with 16-pixel patches. The 16-block 3D transformer uses $4\times4\times4$ windows and at most 32 evidence tokens per query. We sample using 16 uniform Euler steps without classifier-free guidance.

During training, we decode $\hat g_1=g_E+\widetilde M[u_t+(1-t)v_\theta]$ from one velocity evaluation and minimises $\mathcal L_{\mathrm{FM}}+\mathbb E_t[t^2\mathcal L_{\mathrm{scene}}(\hat g_1)]+0.1\mathcal L_{\mathrm{cal}}$. RGB, depth, free-space, occupancy and road losses have weights 0.1, 1, 0.1, 0.2 and 0.05, respectively, and are normalised by valid support. The $t^2$ factor downweights scene supervision near $t=0$, while velocity regression covers the full interval. Gradients pass through the endpoint and decoder without unrolling sampling.

\begin{table*}[t]
\centering\tabstyle
\caption{\textbf{Retrieval-based localisation error (m).} Mid. is the gap-midpoint error. 3-pos. is the median error over the start, midpoint and end of each gap. Dataset scores average the corresponding per-gap statistics. Error is the along-route distance between the query and retrieved real-image positions. Bold indicates the best compared method, excluding the reference rows. Dashes indicate unreported entries.}
\label{tab:placement}
\begin{tabular*}{\textwidth}{@{\extracolsep{\fill}}lrrrrrrrr@{}}
\toprule
&\multicolumn{2}{c}{TruckDrive}&\multicolumn{2}{c}{ZOD}&\multicolumn{2}{c}{Waymo}&\multicolumn{2}{c}{nuScenes}\\
\cmidrule(lr){2-3}\cmidrule(lr){4-5}\cmidrule(lr){6-7}\cmidrule(l){8-9}
Method&Mid.\,$\downarrow$&3-pos.\,$\downarrow$&Mid.\,$\downarrow$&3-pos.\,$\downarrow$&Mid.\,$\downarrow$&3-pos.\,$\downarrow$&Mid.\,$\downarrow$&3-pos.\,$\downarrow$\\
\midrule
Real reference images (reference) & 3.6 & 3.6 & 2.8 & 2.9 & 2.5 & 2.3 & -- & --\\
Random route frame & -- & 117.6 & -- & 165.5 & -- & 27.7 & -- & 110.0\\
Generated frames, positions shuffled & -- & 58.0 & -- & 130.6 & -- & 23.6 & -- & 68.3\\
\midrule
VACE-14B~\cite{vace} & 8.3 & 5.8 & 12.7 & 16.4 & 10.8 & 4.1 & 28.6 & 21.2\\
VACE-1.3B~\cite{vace} & 13.9 & 12.5 & 19.5 & 28.5 & 14.9 & 5.2 & 57.5 & 28.5\\
VACE-14B, no geometry & 44.3 & 18.5 & 19.6 & 14.4 & 12.4 & 7.3 & 30.2 & 23.0\\
Stable Virtual Camera~\cite{svc} & 46.5 & 25.8 & 125.1 & 66.3 & 23.7 & 7.4 & 51.5 & 27.5\\
Vista~\cite{vista} & 12.6 & 14.4 & 77.8 & 65.7 & 13.7 & 9.7 & 28.8 & 24.2\\
InfiniCube~\cite{infinicube} & 198.5 & 128.1 & 180.2 & 177.6 & 28.7 & 23.7 & 77.1 & 68.1\\
Sat3DGen~\cite{sat3dgen} & 32.2 & 96.2 & 247.4 & 223.8 & 22.4 & 29.4 & 105.0 & 99.5\\
Anchor reprojection & 50.3 & 26.0 & 133.8 & 65.3 & 18.1 & 10.5 & 66.9 & 35.4\\
Reprojection + Difix3D+~\cite{difix3d} & 59.1 & 34.4 & 150.3 & 84.0 & 24.0 & 12.8 & 68.5 & 40.4\\
\ours & \textbf{5.1} & \textbf{5.2} & \textbf{10.6} & \textbf{10.4} & \textbf{7.6} & \textbf{3.8} & \textbf{22.2} & \textbf{15.4}\\
\bottomrule
\end{tabular*}
\end{table*}

\subsection{Persistent scene and layered roads}
\label{sec:decode}
Initialised from the reference autoencoder's decoder and trained jointly with the flow, the shared decoder produces one scene for all query cameras. We keep the reference encoder frozen. Predicted occupancy and uncertainty select 0.5~m refinement cells without target occupancy, yielding at most 500,000 Gaussians with means, scales, rotations, opacity and degree-2 spherical-harmonic colour.

We represent three road slots along permitted planar centrelines using cubic B-splines with 4~m knot spacing:
\begin{equation}
\begin{aligned}
z_\ell(\xi,r)&=\sum_iB_i(\xi)(a_{\ell i}+b_{\ell i}r+c_{\ell i}r^2),\\
w_\ell(\xi)&=2+\operatorname{softplus}\!\left(\sum_iB_i(\xi)d_{\ell i}\right).
\end{aligned}
\label{eq:road}
\end{equation}
Here $\xi$ is centreline arc length, $r\in[-1,1]$ is normalised lateral position, and $w_\ell$ is total width in metres, giving lateral offset $rw_\ell/2$. Predicted surface and layer assignments associate road Gaussians with splines. We project their centres onto these surfaces before losses and rendering in both training and inference. Covariances use the local tangent frame with bounded normal thickness. Other Gaussians retain their decoded positions.

During training, we select the lowest-cost assignment among six layer permutations using height, connectivity and presence costs, and backpropagate through the selected losses. Reference layers supervise training only, while inference uses permitted observations. Input planar centrelines remain distinct from reference centrelines used for supervision and scoring. Missing roads, failed extraction, removed channels or no-match parent sources invalidate centreline support and leave only the generic decoder. We share noise across overlapping cells according to their global coordinates. Overlap losses penalise occupancy, depth, road-height and slope differences, and deterministic spatial ownership stitches the Gaussians. We then evaluate generated scenes before applying any rejection or fallback.

\begin{table*}[t]
\centering\tabstyle
\caption{\textbf{Matched-backbone coordinate ablations under common overhead translation.} All overhead layers move together. Midpoint localisation error (Loc., m) is averaged equally across four datasets. Central-third LPIPS is averaged equally across TruckDrive, ZOD and Waymo. All variants retain the source-posterior structure, road decoder and tile processing. The 0~m case retains native registration error.}
\label{tab:ablation}
\begin{tabular*}{\textwidth}{@{\extracolsep{\fill}}lrrrrrrrr@{}}
\toprule
&\multicolumn{2}{c}{0~m}&\multicolumn{2}{c}{3~m}&\multicolumn{2}{c}{5~m}&\multicolumn{2}{c}{10~m}\\
\cmidrule(lr){2-3}\cmidrule(lr){4-5}\cmidrule(lr){6-7}\cmidrule(l){8-9}
Coordinates&Loc.\,$\downarrow$&LPIPS\,$\downarrow$&Loc.\,$\downarrow$&LPIPS\,$\downarrow$&Loc.\,$\downarrow$&LPIPS\,$\downarrow$&Loc.\,$\downarrow$&LPIPS\,$\downarrow$\\
\midrule
Identity & 12.13 & 0.493 & 13.80 & 0.502 & 16.80 & 0.523 & 23.30 & 0.565\\
Unmarginalised & 11.78 & 0.490 & 12.90 & 0.497 & 15.10 & 0.511 & 19.40 & 0.542\\
Full GeoWeave & 11.38 & 0.489 & 11.95 & 0.493 & 13.28 & 0.502 & 15.80 & 0.524\\
\bottomrule
\end{tabular*}
\end{table*}

% \begin{table*}[t]
% \centering\tabstyle
% \caption{\textbf{Displacement-based image-score calibration.} Real-image pairs from the same drive are compared at the stated route separations, using one representative evaluation gap per dataset.}
% \label{tab:calibration}
% \begin{tabular*}{\textwidth}{@{\extracolsep{\fill}}lrrrrrrrrr@{}}
% \toprule
% &\multicolumn{3}{c}{5~m apart}&\multicolumn{3}{c}{10~m apart}&\multicolumn{3}{c}{20~m apart}\\
% \cmidrule(lr){2-4}\cmidrule(lr){5-7}\cmidrule(l){8-10}
% Dataset&LPIPS\,$\downarrow$&PSNR\,$\uparrow$&SSIM\,$\uparrow$&LPIPS\,$\downarrow$&PSNR\,$\uparrow$&SSIM\,$\uparrow$&LPIPS\,$\downarrow$&PSNR\,$\uparrow$&SSIM\,$\uparrow$\\
% \midrule
% TruckDrive & 0.150 & 24.93 & 0.807 & 0.202 & 22.27 & 0.771 & 0.229 & 20.94 & 0.758\\
% ZOD & 0.325 & 21.70 & 0.653 & 0.365 & 20.57 & 0.632 & 0.379 & 19.67 & 0.620\\
% Waymo & 0.409 & 19.42 & 0.634 & 0.427 & 18.45 & 0.624 & 0.443 & 18.01 & 0.616\\
% \bottomrule
% \end{tabular*}
% \end{table*}

\section{Experiments}
\label{sec:experiments}
We evaluate one scene per gap for stochastic methods. All scenes are rendered at the prescribed camera poses, and outputs without native Gaussians are fitted to 3DGS. Table~\ref{tab:main} lists each method's conditioning, including anchor availability, LiDAR and overhead information. Cross-method scores compare these adapted pipelines under their stated inputs. The matched-backbone ablations use identical observations to test the flow coordinates and Schur correction. StreetCrafter~\cite{streetcrafter} appears only in qualitative comparisons. Detailed baseline adaptations are given in \suppref{S7}.

\subsection{Rendering fidelity across coverage gaps}
Table~\ref{tab:main} reports the full gap and its central third separately. The central third lies farther along the route from the boundary anchors and is the focus of our completion comparison. GeoWeave-MF has the highest reported PSNR and SSIM and the lowest LPIPS in this region on all three paired datasets. The differences are not uniform across metrics. On Waymo, its central-third LPIPS is 0.553 versus 0.557 for reprojection with Difix3D+, while anchor reprojection has lower full-gap LPIPS. Figures~\ref{fig:qualitative} and~\ref{fig:geometry} show matched colour views and qualitative depth.

\subsection{Spatial localisation and zero-shot generalisation}
We emphasise midpoint localisation because it evaluates the gap centre without combining its error with the two boundary queries (Table~\ref{tab:placement}). On zero-shot nuScenes, GeoWeave-MF has a midpoint error of 22.2~m, compared with 28.6~m for VACE-14B, a 22.4\% reduction. Its corresponding three-position score is 15.4~m. On Waymo, the midpoint errors are 7.6 and 10.8~m, whereas the three-position scores are 3.8 and 4.1~m. The two statistics therefore describe different aspects of completion.

\subsection{Ablation study}
\label{sec:ablation}
Table~\ref{tab:ablation} compares matched inputs and backbones. Identity sets $M=I$ while retaining the information features. Unmarginalised retains information-dependent coordinates but omits the Schur correction. At native registration, the full model reduces midpoint error from 11.78 to 11.38~m (3.4\%) and central-third LPIPS from 0.490 to 0.489 relative to the unmarginalised variant. At 10~m translation, these differences widen to 3.60~m (18.6\%) and 0.018 LPIPS. From 0 to 10~m, error increases by 4.42~m for the full model, 11.17~m for identity coordinates and 7.62~m without marginalisation.

\section{Limitations and evaluation scope}
Complex multi-level road layouts remain challenging, and generated textures do not fully represent reference images. Temporal differences between maps and street observations may cause new buildings to be omitted. All generated scenes are scored before rejection or fallback, with one sample per gap for stochastic methods. Planar centrelines are inputs; nuScenes localisation depends on cross-date gallery coverage. \suppref{S10} provides failure cases, and \suppref{S4.4} discusses real-image displacement examples.

\section{Conclusion}
GeoWeave pairs georeferenced driving scans with overhead data for 3D city scene completion. GeoWeave-MF uses registration-marginalised information to define flow coordinates and decodes a persistent Gaussian scene. Midpoint retrieval evaluates completion away from boundary queries, while matched-backbone tests yield small native-registration gains and lower degradation under common overhead translations. These experiments support the information-coordinate formulation within the evaluated setting.

\section*{Acknowledgements}
This research is supported by the Australian Research Council (ARC) under the Discovery Project scheme (Project ID: DP240101926).

\section*{LLM Usage Statement}
Large language models were used solely to assist with manuscript writing and language editing, including grammar, wording, and clarity. All AI-assisted text was reviewed and revised by the authors, who take full responsibility for the final manuscript.
{\small\bibliographystyle{ieeenat_fullname}\bibliography{references}}
\end{document}